\pdfoutput=1
\documentclass{article}
\usepackage{iclr2027_conference,times}

\usepackage{amsmath,amssymb,amsthm}
\usepackage{booktabs}
\usepackage{graphicx}
\usepackage[hidelinks]{hyperref}
\usepackage{url}
\usepackage{xcolor}
\newcommand{\rev}[1]{#1}

\newtheoremstyle{tightplain}{3pt}{3pt}{\itshape}{}{\bfseries}{.}{5pt plus 1pt minus 1pt}{}
\theoremstyle{tightplain}

\newtheorem{lemma}{Lemma}
\newtheorem{corollary}{Corollary}
\newtheorem{proposition}{Proposition}

\newcommand{\R}{\mathbb{R}}
\newcommand{\norm}[1]{\left\lVert #1 \right\rVert}
\newcommand{\KAB}{K_{AB}}
\newcommand{\KAA}{K_{AA}}
\newcommand{\KBB}{K_{BB}}
\newcommand{\dz}{\Delta z_A}
\newcommand{\gB}{g_B}
\newcommand{\HB}{H_B}
\newcommand{\Pk}{P_k}

\iclrfinalcopy
\title{Tangent Geometry Structures\\ Fine-Tuning Forgetting}
\author{Ido Nitzan Hidekel \& Dan Raviv \\ Tel Aviv University}

\begin{document}
\maketitle

\begin{abstract}
Fine-tuning can degrade capabilities that a model acquired before adaptation, but it is
usually unclear before training which capabilities will be affected. We study this problem
in the model's local tangent space and show that forgetting has a structured geometry
there.
Under gradient flow, the change in old-task outputs admits an exact decomposition: the
new-task loss gradient is transported into the old-task function space through the
cross-task tangent kernel $\KAB$. This identity separates the forcing induced by the
incoming task from the geometry through which it affects existing outputs. In
small-output regimes, the resulting forgetting drift is strongly anisotropic and
concentrates along leading eigendirections of the old-task kernel $\KAA$. This structure
suggests a pre-adaptation diagnostic: evaluate the tangent geometry once, before any
parameter update, and use it to rank which outputs or capabilities are most likely to
move.
We test this prediction across vision models and four language-model families. For LoRA fine-tuning of language models, the resulting unnormalised
cross-task gradient score ranks held-out capability changes before training,
including on three model families not used during development. \rev{Cosine-normalised gradient similarity, even with its sign aligned to the score, ranks
them less accurately in every configuration}, indicating that the gradient magnitude removed
by normalization contains information relevant to interference. The tangent-space
formulation also predicts an optimizer dependence: incorporating the AdamW preconditioner
improves the one-step prediction under AdamW but not under SGD, as confirmed by
permutation controls.
For frozen representations, we further derive a Gauss--Newton correction for
cross-entropy. The curvature-aware operator predicts realised output drift better than a
curvature-free predictor even when the latter is given an oracle scalar ridge parameter.
When representations are allowed to change, the tangent kernel rotates and the quality of
a pre-adaptation predictor degrades with training, giving it a measurable validity
horizon. Finally, constraining the vulnerable eigenspace identified by the tangent
geometry reduces forgetting in vision models and cross-entropy degradation in language
models.
Our results characterize forgetting as a structured, locally predictable phenomenon in
function space. The proposed diagnostic predicts relative vulnerability rather than
forgetting magnitude, and is most reliable over short adaptations for which the local
tangent geometry remains informative.
\end{abstract}

\section{Introduction}
Fine-tuning adapts a deployed model $\theta_A$ by training it further on an incoming task
$B$. This usually improves task $B$ and
can degrade capabilities the model already has
\citep{mccloskey1989catastrophic,french1999catastrophic,goodfellow2014empirical}, safety
alignment among them \citep{luo2024empirical,qi2024finetuning}. Most measures of
forgetting report what was lost after fine-tuning, and most defences act once adaptation
is under way, constraining parameters \citep{kirkpatrick2017ewc}, gradient subspaces
\citep{saha2021gpm}, stored outputs \citep{li2017lwf,pan2020fromp} or rehearsed examples
\citep{buzzega2020der}. We ask a question that comes earlier: before fine-tuning begins,
can we predict which of the model's existing capabilities are most vulnerable?

\looseness=-1 Existing analyses answer adjacent questions, and the difference is granularity.
Parameter-importance methods identify weights that matter for the old task
\citep{kirkpatrick2017ewc,zenke2017si}, task-similarity measures return one compatibility
number per task pair \citep{doan2021ntkoverlap,lee2021teacherstudent}, and influence
methods attribute a fixed test loss to training points
\citep{koh2017influence,pruthi2020tracin}. None describes how an incoming task changes
individual old-task outputs, which is what a ranking over capabilities needs.

\begin{figure}[t]\centering
\includegraphics[width=0.90\textwidth]{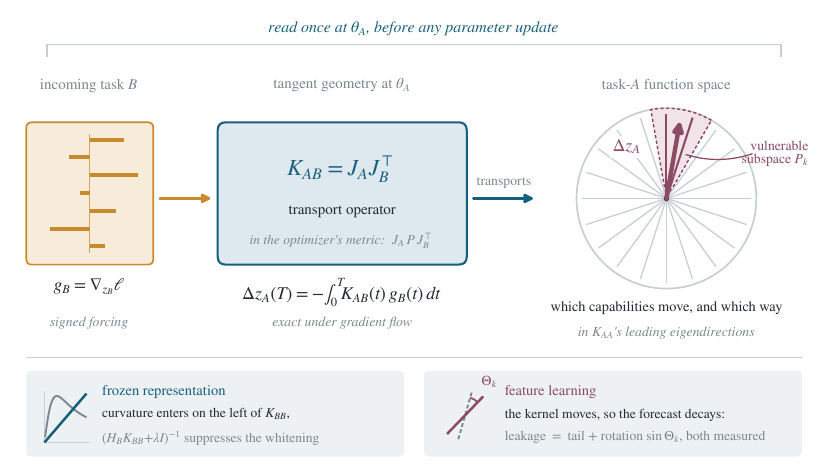}
\caption{How a fine-tune changes old-task outputs. Task $B$ supplies a signed forcing
$\gB$ in its own logit space (left), the cross-task tangent kernel $\KAB=J_AJ_B^\top$
maps that forcing into changes of task-$A$ outputs (centre), and we decompose the
resulting drift in the eigenbasis of $\KAA$ (right).}\label{fig:concept}
\end{figure}

We therefore study forgetting in function space rather than in parameter space. At
$\theta_A$ the Jacobians $J_A$ and $J_B$ of old-task and new-task outputs give
$\KAB=J_AJ_B^\top$, which links the two function spaces. Under gradient flow on task $B$ the old-task logits satisfy
$\dot z_A=-\KAB(t)\,\gB(t)$, where $\gB$ is the task-$B$ loss gradient in logit space, so
we call $\KAB$ the transport operator (Figure~\ref{fig:concept}).

Because the transported drift lies in task-$A$ function space, we decompose it in the
eigenbasis of $\KAA=J_AJ_A^\top$, where it turns out to be strongly anisotropic. On
Split-CIFAR-10, where the output space is small, about ten of two hundred directions
carry $90\%$ of the realised change. This is not universal: on frozen backbones with
$C{=}100$ classes the same measurement is much weaker, and reaching $90\%$ takes roughly
half of the available directions (App.~\ref{app:proofs}). We therefore claim structured
alignment with the tangent geometry rather than universal low rank.

\looseness=-1 The identity uses $\KAB(t)$, which is not available before training. We evaluate the
tangent geometry once at $\theta_A$ instead, and that substitution is the approximation
this paper tests. Used this way, the score ranks per-capability change on four language-model families,
three never used during development, at a pooled Spearman of $0.76$--$0.79$
(\S\ref{sec:exp_llm}). It also orders which sentiment examples a LoRA
\citep{hu2022lora} fine-tune of Pythia-1.4B \citep{biderman2023pythia} will damage, in a
setting where that fine-tune costs up to $29$ accuracy points. We predict rankings, not magnitudes. \rev{The score beats sign-aligned gradient similarity
in $18/18$ configurations, and running one or two real fine-tuning steps ranks better still
(\S\ref{sec:horizon}).}

Three extensions follow from the same view. Cross-entropy changes the local transport
through a Gauss--Newton factor acting on $\KBB$ before inversion
(Propositions~\ref{cor:cegn} and~\ref{prop:cegn}). A moving representation moves the
kernel, limiting how long a predictor evaluated at $\theta_A$ stays accurate
(Lemma~\ref{thm:rotate}). Under preconditioned optimization the identity holds in the
optimizer's own metric (\S\ref{sec:precond}). Finally, if the tangent geometry identifies
the vulnerable directions, constraining them should reduce forgetting. We test this with
the spectral penalty of \citet{hidekel2026lowrank} and treat the outcome as evidence for
the structural interpretation, not as a new method.

We make four contributions:
\begin{itemize}
    \item \textbf{Prospective tangent-space prediction.}
    Starting from the exact chain-rule transport identity for old-task outputs\rev{, whose
    fixed-kernel form is \citet{hidekel2026lowrank}'s,} we formulate a prospective tangent-space predictor and extend its local form to cross-entropy curvature and preconditioned optimizers
    (\S\ref{sec:frozen}--\S\ref{sec:precond}).

    \item \textbf{Pre-adaptation vulnerability ranking.}
    We show that this geometry can be evaluated before adaptation and used to rank vulnerable outputs, examples, and held-out capabilities across five frozen vision backbones, one representation-changing CLIP fine-tune, and four language-model families
    (\S\ref{sec:exp}).

    \item \textbf{Validity horizon under feature learning.}
    We measure when the local approximation breaks down. \rev{Eq.~\eqref{eq:errdecomp} separates kernel movement from forcing change, and we measure
    both along the real run}
    (\S\ref{sec:exp_feat}, \S\ref{sec:horizon}).

    \item \textbf{Structural intervention.}
    We show that constraining the identified directions reduces forgetting, and that a matched-rank control changes the result when only the protected subspace is changed
    (\S\ref{sec:protect}).
\end{itemize}

\section{Related Work}
\textbf{Tangent kernels, task overlap and continual learning.} The fixed neural tangent
kernel \citep{jacot2018ntk,lee2019wide,chizat2019lazy} is the limit in which we evaluate
the transport operator, and whether practical fine-tuning remains near that regime has
been studied separately \citep{malladi2023kernel,jang2024lora,afzal2025linearization}.
Width and lazy-training effects have also been linked to reduced continual-learning
forgetting \citep{mirzadeh2022wide}. \citet{doan2021ntkoverlap} introduced the NTK
overlap matrix, built from the same cross-task kernel $K_{AB}$, and kernel analyses of
continual learning predict aggregate task-pair interference
\citep{karakida2022continual,lee2021teacherstudent,evron2022catastrophic,goldfarb2024joint}.
These works summarise compatibility at the task level; we instead use signed transport
through $K_{AB}$ to rank individual old-task outputs before adaptation. The closest
example-level work \citep{jin2025demystifying} completes an observed task-by-example
forgetting matrix and therefore requires a bank of measured fine-tunes, whereas our
input is only $\theta_A$ and the incoming task. Related recent analyses study spectral
or subspace structure of adaptation \citep{spectralimbalance2026,shuttleworth2025illusion,subspacegeometry2026}.
The algebra is also close to influence functions: Eq.~\eqref{eq:cegn} is a group
influence estimate with Gauss--Newton curvature \citep{koh2017influence}, whose
no-solve limit has the TracIn inner-product form \citep{pruthi2020tracin}. The
difference is prospective use: we predict the output change caused by an incoming
fine-tune rather than attribute an already observed loss (\S\ref{sec:exp_llm}).
\rev{We inherit the overlap matrix of \citet{doan2021ntkoverlap}, the TracIn form, and the
fixed-kernel predictor, eigenspace reading and penalty of \citet{hidekel2026lowrank}; new
here are the cross-entropy and preconditioned transport, prospective per-capability ranking
with matched controls, and the measured horizon. \citet{liang2026grokked} use forget--retain
gradient alignment to choose what to unlearn; we predict collateral change from a candidate
fine-tune.}

\textbf{Forgetting in fine-tuned language models.} Fine-tuning can damage held-out
capabilities \citep{luo2024empirical,shi2024llmsurvey,scialom2022finetuned}, with less
forgetting under LoRA \citep{biderman2024lora} and at larger scale
\citep{ramasesh2022scale,ramasesh2021anatomy}. Several mechanism-level accounts are
particularly close. \citet{kotha2024understanding} attribute substantial apparent loss
to task inference shifting toward the fine-tuning format, which we recover as a
boundary regime (\S\ref{sec:horizon}). \citet{li2024revisiting} connect LLM
forgetting to loss-landscape sharpness and mitigate it with sharpness-aware
optimization. \citet{yang2026gradsim} derive a parameter-level gradient-similarity
account: their cosine uses the same two gradients as our scalar transport score but
divides out the per-capability gradient norm, which the transport identity retains.
\rev{Their cosine has the opposite sign convention to our score; with the sign aligned it
still ranks below transport in $18/18$ configurations} (\S\ref{sec:exp_llm}). Recent work studies continual post-training through the
covariance geometry of parameter updates \citep{wang2026geometryconflict}; our object
is instead the cross-task tangent map from the incoming loss gradient to individual
pre-existing outputs, evaluated before the update. Low-dimensional structure of
fine-tuning and tangent-space model editing are complementary observations
\citep{aghajanyan2021intrinsic,mirzadeh2021linear,ortizjimenez2023tangent,ilharco2023task,wortsman2022robust}.

\textbf{Continual-learning defences.} Existing methods protect weights or gradient
subspaces \citep{kirkpatrick2017ewc,zenke2017si,saha2021gpm,farajtabar2020ogd}, replay
data \citep{chaudhry2019er,buzzega2020der}, or stored function values
\citep{li2017lwf,pan2020fromp,titsias2020functional,rudner2022sfsvi}. Our intervention
uses the last category only as a structural test: it anchors the top-$k$ eigenspace of
$K_{AA}$ rather than proposing a new state-of-the-art continual-learning method.
\rev{LoRA continual-learning methods constrain the adapter in parameter space
\citep{wang2023olora,liang2024inflora,luo2026keeplora,zheng2026ewclora}; the output-space
anchor composes with them (App.~\ref{app:ablation}).} We
also use results on kernel evolution \citep{bordelon2022kernelevolution,atanasov2022silent,fort2020deep},
Davis--Kahan bounds \citep{davis1970rotation,yu2015davis}, and Gauss--Newton curvature
\citep{martens2020natural}.

\section{Setup}\label{sec:setup}
Let $\theta_A$ be the pre-adaptation model and $\theta_T$ the model after $T$ units of
fine-tuning on task $B$. Task $A$ is the set of capabilities we want to keep. We monitor
task $A$ through $n_A$ fixed probes $X_A$ and train on $n_B$ inputs $X_B$, working in
logit space throughout. Stacking gives $z_A(\theta)\in\R^{m_A}$ and
$z_B(\theta)\in\R^{m_B}$ with $m_A=n_AC$ for $C$ classes, and the forgetting drift is
$\dz(T)=z_A(\theta_T)-z_A(\theta_A)$. The Jacobians
$J_A=\partial z_A/\partial\theta$ and $J_B=\partial z_B/\partial\theta$ generate
$\KAA=J_AJ_A^\top$, $\KAB=J_AJ_B^\top$ and $\KBB=J_BJ_B^\top$. The task-$B$ loss enters
only through its logit-space gradient $\gB=\nabla_{z_B}\ell$, the forcing: for
cross-entropy $g_i=p_i-e_{y_i}$ with per-sample Hessian
$H_i=\mathrm{diag}(p_i)-p_ip_i^\top$ collected into the block-diagonal $\HB$, and for
squared error the residual $r_B=z_B-y_B$. Finally $\Pk(t)$ projects onto the top-$k$
eigenspace of $\KAA(t)$.

\section{Structure in the Frozen Regime}\label{sec:frozen}
We first fix the representation, which separates function-space transport from movement
of the kernel itself (\S\ref{sec:featlearn}). Everything below is evaluated at $\theta_A$.

\begin{proposition}[Forgetting identity]\label{thm:path}
Assume (A1) $z_A,z_B$ are $C^1$ in $\theta$ near the path, (A2) task $B$ is trained
by gradient flow $\dot\theta=-\nabla_\theta L$, (A3) probes are fixed, and (A4)
$T<\infty$. Then
\begin{equation}\label{eq:path}
\dz(T)=-\int_0^T \KAB(t)\,\gB(t)\,dt,\qquad
\Delta z_B(T)=-\int_0^T \KBB(t)\,\gB(t)\,dt .
\end{equation}
\end{proposition}

The result follows from the chain rule. Since $\nabla_\theta L=J_B^\top\gB$, the update
induced by task $B$ changes task-$A$ outputs as
$\tfrac{d}{dt}z_A(\theta(t))=J_A\dot\theta=-\KAB(t)\gB(t)$. No width or
linearisation assumption is used. The NTK regime is the special case
$\KAB(t)\equiv\KAB(0)$. For a discrete gradient step of size $\eta$, Taylor expansion
under a locally Lipschitz Jacobian gives
$\Delta z_A=-\eta K_{AB}g_B+O(\eta^2)$. The approximation tested later replaces the time-varying
kernel by quantities evaluated at $\theta_A$. Because the transported drift lies in the
range of $\KAA(t)$, we analyse it in the eigenbasis of $\KAA$. Range membership is all
the identity supplies. That the drift concentrates in the \emph{leading} eigendirections
is measured (Figure~\ref{fig:energy}), not implied.

\begin{corollary}[Fixed-kernel limit]\label{cor:fixed}
Freeze the kernels at $\theta_A$ (lazy regime) and take squared error. Then
$r_B(t)=e^{-\KBB t}r_B(0)$ and Eq.~\eqref{eq:path} integrates in closed form to
\begin{equation}\label{eq:fixed}
\dz(T)=-\KAB\,\KBB^{+}\bigl(I-e^{-\KBB T}\bigr)\,r_B(0)
\;\xrightarrow[\;T\to\infty\;]{}\;-\KAB\KBB^{+}r_B(0),
\end{equation}
the pseudoinverse sufficing because forcing in the null space of $\KBB$ never
reaches $\KAB$.
\end{corollary}
Replacing the $\KBB$ filter in Eq.~\eqref{eq:fixed} by its ridge form gives the
curvature-free reference
$-\KAB(\KBB+\lambda I)^{-1}r_B(0)$ used below.
Under squared error the fixed-kernel dynamics in Eq.~\eqref{eq:fixed} are exact;
the ridge form is used as a regularised reference for the cross-entropy experiments.

\subsection{Cross-entropy curvature}
For cross-entropy the task-$B$ gradient changes as the logits change, so the closed form
above does not apply. We build a local Gauss--Newton model of the run around $\theta_A$.

\begin{proposition}[CE Gauss--Newton local predictor]\label{cor:cegn}
Minimizing the ridge Gauss--Newton model of task $B$ at $\theta_A$, the second-order
Taylor model with the $\sum_j g_{B,j}\nabla^2_\theta z_{B,j}$ term dropped,
$\gB^\top J_B\delta\theta+\tfrac12\delta\theta^\top J_B^\top\HB J_B\delta\theta
+\tfrac{\lambda}{2}\norm{\delta\theta}^2$ at fixed $\lambda>0$ (a
Levenberg--Marquardt ridge, so the objective is strictly convex), the minimizer's
old-task drift is
\begin{equation}\label{eq:cegn}
\dz^{\mathrm{GN}}=-\KAB\,(\HB\KBB+\lambda I)^{-1}\,\gB .
\end{equation}
\end{proposition}
Equation~\eqref{eq:cegn} is that local model in kernel form by push-through algebra
(App.~\ref{app:proofs}). Relative to the curvature-free reference, $\HB$ modifies $\KBB$
before the inverse is taken. Setting $\HB=I$ recovers the curvature-free ridge
transport operator of Corollary~\ref{cor:fixed}, with the residual forcing replaced by
the local cross-entropy gradient. No Newton step is required: Eq.~\eqref{eq:cegn} is a ridge-regularised local
Gauss--Newton approximation to the cross-entropy dynamics. Treating $\lambda$ as an
inverse horizon fixes its units to those of $\HB\KBB$ and motivates the scale-normalised
$\lambda=c\,\mathrm{tr}(\KBB)/m_B$ used at language-model scale.

\subsection{Two limits with opposing spectral filters}\label{sec:whiten}
The two operators differ only inside one inverse. Write
$T_{\mathrm{lazy}}=\KAB(\KBB+\lambda I)^{-1}$ for the fixed-kernel operator of
Corollary~\ref{cor:fixed} and $T_{\mathrm{GN}}=\KAB(\HB\KBB+\lambda I)^{-1}$ for the
curvature-aware one.

\begin{proposition}[Lazy and confident-curvature limits induce opposing spectral
filters]\label{prop:cegn}
Let $J_B=U\Sigma V^\top$. Then
$T_{\mathrm{lazy}}=J_AV\,\mathrm{diag}\!\big(\tfrac{\sigma_i}{\sigma_i^2+\lambda}\big)U^\top$,
while in the confident limit $\HB\to0$,
$T_{\mathrm{GN}}\to\lambda^{-1}\KAB=\lambda^{-1}J_AV\,\mathrm{diag}(\sigma_i)\,U^\top$.
The lazy filter $\sigma/(\sigma^2+\lambda)$ is non-monotone, peaking at
$\sigma=\sqrt\lambda$ and decaying as $1/\sigma$: it \emph{whitens} \rev{the singular directions of $J_B$ that $\KAB$ weights by $\sigma_i$}. The
confident-limit filter $\sigma$ is monotone\rev{. The operators share the factor $J_AV$, so
their stable ranks follow the filters' only up to $\kappa(J_AV)^2$ (App.~\ref{app:proofs})}.
\end{proposition}

The two limits make the empirical distinction testable. The lazy solve applies the
non-monotone filter $\sigma/(\sigma^2+\lambda)$, while confident cross-entropy
approaches the unwhitened transport $\lambda^{-1}K_{AB}$. On the five frozen
backbones the curvature-aware operator is \rev{measured to be} $1.4$--$1.7\times$ narrower in stable rank
than the lazy one, and it predicts realised drift more accurately even against an
oracle scalar ridge (Table~\ref{tab:frozen}). Ridge-scale and fixed-ridge controls are in App.~\ref{app:lambda}.

\section{Beyond the Frozen Euclidean Regime}\label{sec:featlearn}
\looseness=-1 The predictor is evaluated at $\theta_A$. If fine-tuning changes the representation, the
tangent kernel changes with it and the predictor describes a point the model has left.
This section measures how much that costs. The movement can be large: under partial
fine-tuning of a ResNet-18 (\texttt{layer4} and head) the Frobenius drift of $\KAA$ more
than doubles its norm, and the top-$k$ eigenspace rotates by tens of degrees. About half
of the realised drift still lies inside the subspace identified at $\theta_A$
(Figure~\ref{fig:drift}).

\begin{figure}[t]\centering
\includegraphics[width=0.68\textwidth]{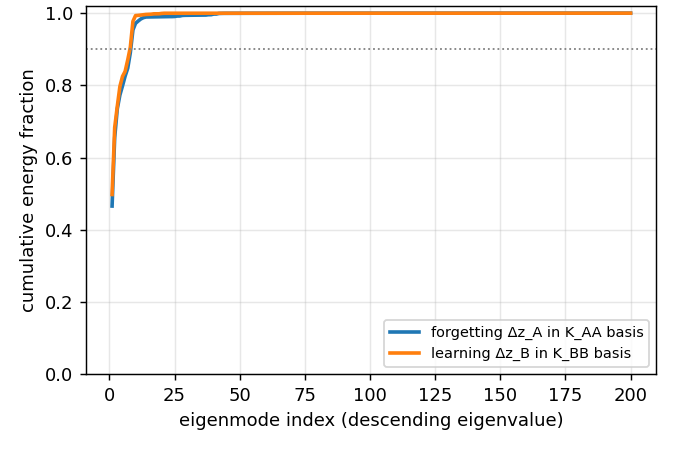}
\caption{Forgetting drift concentrates in a few directions on Split-CIFAR-10. Each curve
shows the share of realised output change captured by the leading directions of the
$\KAA$ eigenbasis (cross-entropy, trained backbone). Both drifts reach $90\%$ within
about ten of two hundred directions.}\label{fig:energy}
\end{figure}

Lemma~\ref{thm:rotate} separates two reasons why a subspace fixed at $\theta_A$ can stop
capturing the drift.

\begin{lemma}[Leakage from geometry movement]\label{thm:rotate}
With $w(t)=\KAB(t)\gB(t)$, $\sin\Theta_k(t)=\norm{(I-\Pk(0))\Pk(t)}_{\mathrm{op}}$, and
$\varepsilon_t=\norm{(I-\Pk(t))w(t)}$ the instantaneous tail,
\[
\norm{(I-\Pk(0))\dz(T)}\le\underbrace{\int_0^T\varepsilon_t\,dt}_{\text{tail of the
\emph{current} geometry}}+\underbrace{\int_0^T\sin\Theta_k(t)\,\norm{w(t)}\,dt}_{\text{subspace
rotation}},
\]
where the rotation term is tied to the measured kernel movement of
Figure~\ref{fig:drift} by the Davis--Kahan variant of \citet{yu2015davis}, through the
top-$k$ eigengap $\gamma_k(0)$ of the unperturbed kernel (App.~\ref{app:proofs}).
\end{lemma}
The bound separates drift already outside the current vulnerable subspace from loss due
to rotation of that subspace away from its orientation at $\theta_A$. In the measured
partial-fine-tuning regime the instantaneous tail remains small while the subspace
rotation is large (Figure~\ref{fig:drift}; details in App.~\ref{app:proofs}), \rev{which points to
kernel movement as the source of expiry; Eq.~\eqref{eq:errdecomp} tests this directly}.
\rev{The lemma bounds leakage, not forecast error. For the one-shot prediction
$\Delta\hat z_A(T)=-T\,\KAB(0)\gB(0)$ the error splits exactly into a geometry and a forcing term,
\begin{equation}\label{eq:errdecomp}
\dz(T)-\Delta\hat z_A(T)=-\!\int_0^T\!\big(\KAB(t)-\KAB(0)\big)\gB(t)\,dt
\;-\;\KAB(0)\!\int_0^T\!\big(\gB(t)-\gB(0)\big)\,dt ,
\end{equation}
which \S\ref{sec:horizon} measures along the real run.}

\subsection{Transport under preconditioned descent}\label{sec:precond}
\looseness=-1 The derivation above assumes gradient flow, whereas practitioners use adaptive
optimizers, which change the metric in parameter space. Under
$\dot\theta=-P(t)\nabla_\theta L$ with $P$ symmetric positive semi-definite, the chain
rule gives $\dot z_A=-K^P_{AB}(t)\gB(t)$ with $K^P_{XY}=J_XPJ_Y^\top$. This is again a
transport operator, so every spectral statement of \S\ref{sec:frozen} carries over.
Taking the ridge in the optimizer's own metric
$\tfrac{\lambda}{2}\lVert\delta\theta\rVert^2_{P^{-1}}$ and applying push-through gives
\begin{equation}\label{eq:precond}
\dz^{\mathrm{GN},P}=-\,K^P_{AB}\,(\HB K^P_{BB}+\lambda I)^{-1}\,\gB .
\end{equation}
AdamW also adds momentum, moving moments,
discrete steps and weight decay, so Eq.~\eqref{eq:precond} is a prediction the experiments
test rather than a description of the optimizer (App.~\ref{app:precond}). For Adam at
$\theta_A$ the early preconditioner is diagonal in $\hat v$ and can be estimated before
any update from squared task-$B$ gradients \citep{malladi2022sdes}, so the predictor stays
pre-adaptation. The prediction is asymmetric and therefore testable: a preconditioner
estimated for AdamW should improve the ranking under AdamW and not under SGD
(\S\ref{sec:exp_llm}).

\section{Experiments}\label{sec:exp}
\looseness=-1 The experiments test four questions in turn: whether tangent-space
transport predicts realised forgetting when the kernel is fixed, what happens when the
representation and kernel move, whether the prediction extends to language-model
fine-tuning and optimizer preconditioning, and over how many steps a predictor evaluated
at $\theta_A$ stays useful.
We use two targets: \emph{drift direction}, the cosine between predicted and realised
change in logits, and \emph{vulnerability ranking}, the rank correlation between predicted
and realised change. Ranking is the main practical target, and every predictor is
evaluated before any parameter update. Ridge settings are fixed in advance and never tuned
per cell (App.~\ref{app:llm}).

\subsection{Frozen-regime prediction}\label{sec:exp_frozen}
With the backbone frozen the tangent kernel does not change during fine-tuning. Two
populations answer different questions here: Split-CIFAR-10 is where we measure concentration
(Figure~\ref{fig:energy}), and Split-CIFAR-100 with five frozen pretrained backbones is
where we test directional prediction and the effect of curvature
(Table~\ref{tab:frozen}). On Split-CIFAR-10 both realised drifts clear a
matched-dimension random-subspace null in every cell (App.~\ref{app:proofs}), and a
random forcing of matched size agrees with neither (Table~\ref{tab:frozen}), so the
structure comes from the task and not from the geometry alone.

\begin{table}[t]\centering\scriptsize
\caption{The predicted drift direction agrees with the realised one on all five frozen
backbones. \emph{Drift cosine} compares predicted and realised directions of output
change. \emph{Oracle scalar} replaces $\HB$ by a per-transition scalar $\alpha I$ fitted
after the fact. \emph{Random} is a forcing of matched size. Operator rank is the stable
rank. Cross-entropy, Split-CIFAR-100, 3 seeds, $\lambda{=}1$ a priori. Ridge-scale and fixed-ridge controls are in \rev{App.~\ref{app:lambda}}.}
\label{tab:frozen}
\setlength{\tabcolsep}{5pt}
\begin{tabular}{lccccc}
\toprule
& \multicolumn{3}{c}{drift cosine} & \multicolumn{2}{c}{operator rank} \\
backbone & forecast & oracle scalar & random & forecast & lazy \\
\midrule
ResNet-18 & $.702{\pm}.006$ & $.687{\pm}.004$ & $0.00$ & 232 & 404 \\
ResNet-50 & $.720{\pm}.009$ & $.708{\pm}.009$ & $0.00$ & 250 & 349 \\
ViT-B/16  & $.761{\pm}.019$ & $.747{\pm}.016$ & $-0.01$ & 249 & 389 \\
DINOv2 ViT-S/14 & $.718{\pm}.010$ & $.705{\pm}.007$ & $-0.01$ & 312 & 438 \\
CLIP ViT-B/32 & $.738{\pm}.021$ & $.723{\pm}.019$ & $0.00$ & 279 & 417 \\
\bottomrule
\end{tabular}
\end{table}

On the five pretrained backbones, frozen so only a linear head moves, the curvature-aware
predicted drift tracks the realised one (Table~\ref{tab:frozen}). The oracle-scalar
column tests a sharper prediction: setting $\HB=\alpha I$ turns $T_{\mathrm{GN}}$ into
$T_{\mathrm{lazy}}$ at ridge $\lambda/\alpha$, so the best per-transition $\alpha$ fitted
after the fact bounds what any overall rescaling can achieve. The forecast leads that
oracle by $+.0116$ to $+.0155$ on all five, a margin that is small but consistent and
that separates curvature structure from rescaling: only $13$--$18\%$ of the much wider
gap to the curvature-free reference survives the oracle (App.~\ref{app:lambda}).
\looseness=-1 This is the only setting in which we separately identify a curvature effect;
the remaining curvature analyses are therefore treated as supporting rather than
primary evidence.

\subsection{Feature learning}\label{sec:exp_feat}
We stress-test a predictor frozen at $\theta_A$ by unfreezing the last transformer
block and projection of CLIP ViT-B/32 \citep{radford2021clip}. Because $96.6\%$ of the
realised drift energy is a common direction shared across probes, raw cosine is
uninformative; after projecting that component out, the forecast still exceeds a
matched-norm random direction by $+.226$ on all five seeds, with the same separation
across a depth ladder and a ViT-B/16 control (App.~\ref{app:capability_pred}). This
supports residual directional information after the kernel moves, but not the practical
ranking claim in this regime: a constant-direction oracle ranks zero-shot damage at least
as well as the forecast ($p{=}0.31$).

\subsection{Language-model scale}\label{sec:exp_llm}

At language-model scale, the calibrated Gauss--Newton predictor is numerically close to
the raw transported forcing $-\KAB\gB$. The experiments in this section therefore test
the transport view itself, rather than the curvature correction. Up to sign,
$-\KAB\gB$ has the same inner-product form as TracIn
\citep{pruthi2020tracin,koh2017influence}, but its use here is different: we evaluate it
before adaptation and ask whether it predicts which existing capabilities will move.

For a capability $A_i$, scalarising the predicted logit change by its old-task loss
gradient gives
\[
    s_i = -\left\langle J_{A_i}^{\top} g_{A_i}, J_B^{\top}\gB\right\rangle .
\]
A cosine similarity between the same gradients removes the norm of the old-task
gradient, whereas the transport score retains it. The preconditioned version of
\S\ref{sec:precond} further replaces the Euclidean inner product by the optimizer's
metric. We evaluate these quantities on Qwen2.5 models using twenty held-out MMLU
subjects, then repeat the same protocol without retuning on Llama-3.2, Mistral-7B, and
Phi-3.5 (App.~\ref{app:llm}).

\begin{figure}[t]\centering
\includegraphics[width=1.0\textwidth]{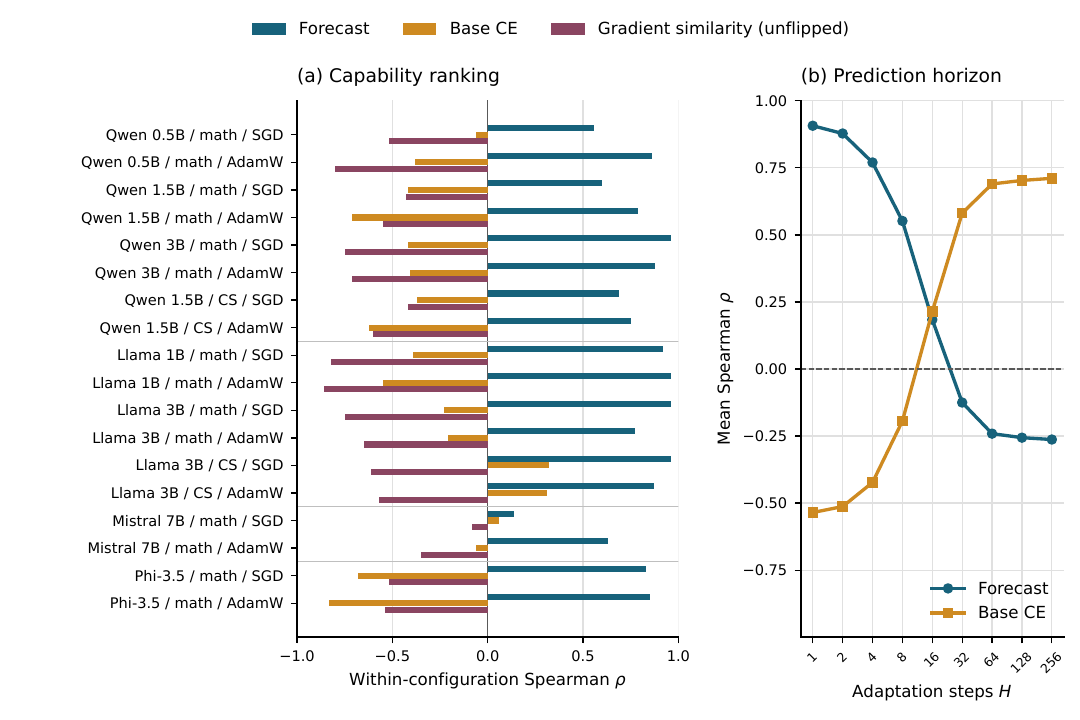}
\caption{Per-capability prediction at language-model scale. \textbf{(a)} Rank correlation
with realised capability change. Each row is one model/task/optimizer configuration;
large markers show family means. The transport forecast is positively correlated with
realised change, whereas cosine-normalised gradient similarity is negatively correlated
\rev{in its conventional sign (\S\ref{sec:exp_llm})}.
\textbf{(b)} On Qwen, the forecast is strongest early in adaptation and gradually loses
predictive power as training proceeds; prior competence becomes the better predictor
between eight and sixteen steps.}\label{fig:results}
\end{figure}

\begin{table}[t]\centering\scriptsize
\caption{Prospective capability ranking at the four-step horizon. The Qwen split was
used for development; the three held-out families were evaluated with the procedure
frozen. Precision@$5$ measures recovery of the realised five most-damaged subjects.}
\label{tab:mainforecast}
\setlength{\tabcolsep}{6pt}
\begin{tabular}{lcccc}
\toprule
split & cells & mean Spearman $\rho$ & positive cells & precision@$5$ \\
\midrule
Qwen development & 40 & $+.760{\pm}.229$ & $39/40$ & $.705$ \\
held-out families & 50 & $+.789{\pm}.256$ & $49/50$ & $.716$ \\
pooled & 90 & $+.776$ & $88/90$ & $.711$ \\
\bottomrule
\end{tabular}
\end{table}

The main result is that a single tangent evaluation at $\theta_A$ predicts the relative
signed movement of held-out capabilities before fine-tuning. On the Qwen development
grid, the forecast is positive in 39 of 40 cells. After freezing the procedure, the same
result transfers to the three held-out model families: 49 of 50 cells remain positive
(Table~\ref{tab:mainforecast}). The experiment is a ranking problem rather than a claim
about absolute forgetting magnitude: at this short horizon many subjects improve, and
the predictor orders which capabilities move and in which direction.

This ordering is not explained by unsigned task overlap or by gradient magnitude alone.
NTK-overlap and CKA baselines show little ability to rank the same capabilities
(Table~\ref{tab:cheap}), while controlling for the old-task gradient norm leaves the
transport ranking essentially unchanged. \rev{Conventional gradient similarity correlates negatively because of its sign: the score is
$-\langle\nabla L_{A_i},\nabla L_B\rangle$, and the sign-aligned cosine ranks at $0.60$/$0.58$
against $0.77$/$0.79$, behind the forecast in $18/18$ configurations (Table~\ref{tab:probe}).} For the more decision-oriented task of identifying the
five most-damaged subjects, the transport forecast reaches precision@$5=0.711$ against
a chance level of $0.25$ (Table~\ref{tab:patk}). Full per-cell results and controls are
reported in App.~\ref{app:llm}.

The four-step MMLU experiments mostly probe small output changes, so we also test a
regime with substantial forgetting. We fine-tune Pythia-1.4B
\citep{biderman2023pythia} from SST-2 \citep[GLUE,][]{wang2018glue} toward QQP, RTE, or
QNLI for 200 steps, producing losses of up to 29 accuracy points on the old task. The
forecast evaluated before adaptation still ranks the examples that will be damaged and
separates examples that later flip from those that remain correct
(App.~\ref{app:llm}).

The optimizer-metric extension gives a second prospective test. At the first step, the
Adam-metric kernel improves the forecast under AdamW and degrades it under SGD, while
permutation controls remove this optimizer-specific advantage
(Table~\ref{tab:pmetric}; App.~\ref{app:llm}). The effect disappears as adaptation moves
away from $\theta_A$, consistent with the local nature of the approximation.

This locality is the main limitation of the predictor. Forecast quality is highest when
the realised movement is small and deteriorates as the fine-tune moves farther from the
initial model. Importantly, the predicted movement magnitude itself provides a useful
warning signal: configurations predicted to move more are also those for which the
ranking is least reliable. We examine this validity horizon directly in
\S\ref{sec:horizon}.

\subsection{How long a predictor evaluated at $\theta_A$ stays useful}\label{sec:horizon}
As training proceeds the model moves away from $\theta_A$ and the local approximation
becomes less accurate. \rev{Eq.~\eqref{eq:errdecomp}} identifies the two terms responsible and
Figure~\ref{fig:results}(b) measures the effect. On the MMLU grid the
ranking is strongest at the first step and decays with adaptation, crossing prior
competence between eight and sixteen steps. On the Pythia per-example suite it remains
predictive through all $200$. \rev{Measured along the real run (Table~\ref{tab:decomp}), Eq.~\eqref{eq:errdecomp} attributes
the expiry to the geometry: updating only the forcing leaves the one-shot ranking unchanged,
updating only the kernel restores it ($0.78$--$0.89$), and the full transported path stays at
$0.86$--$0.91$ through 32 steps. Under SGD the horizon can be anticipated from
$\eta\,\mathrm{tr}(\KBB)/m_B$ ($\rho{=}-0.76$); under AdamW we found no such criterion. The full-path
predictor is the forecast re-linearised at every visited step, so refreshing the geometry along the
run is a direct remedy, at one forecast per refresh.}

\looseness=-1 Two further boundaries are measured. At learning rates $50$--$100\times$ larger, held-out
subjects lose tens of accuracy points at once and the ordering collapses onto prior
competence, the task-inference regime of \citet{kotha2024understanding}, outside the
interference regime described here. The method is therefore a pre-adaptation ranking tool
for short fine-tunes, not a substitute
for running the adaptation. \rev{Run in full, one or two real steps rank the four-step damage
better than the forecast ($0.85$/$0.92$ against $0.77$), as the identity implies, since one step
realises $-\eta\KAB\gB$ to first order. At matched cost the forecast leads: a probe given $2\times$
or $5\times$ its per-candidate cost ranks at $0.31$ and $0.65$ against $0.80$
(Table~\ref{tab:probe}).}
\begin{table}[t]\centering\scriptsize
\caption{Forecast against direct adaptation probes. Top: four-step target of
Table~\ref{tab:llm_grid}; a $k$-step probe runs $k$ real steps of the scored run and ranks subjects
by the damage there, so it is optimistic. Bottom: matched cost, 10 candidate task-$B$ datasets
$\times$ 5 seeds $\times$ 2 optimizers; a one-step probe evaluates as many questions per subject
as its budget allows. Costs per candidate on one idle L40S.}\label{tab:probe}
\setlength{\tabcolsep}{5pt}
\begin{tabular}{lcccc}
\toprule
ranker & $\rho$ (Qwen) & $\rho$ (held-out) & precision@5 & cost\\
\midrule
forecast & $.770$ & $.789$ & $.705$ & $0.93$\,s\\
gradient similarity, sign-aligned & $.599$ & $.575$ & $.530$ & $0.93$\,s\\
1-step probe & $.848$ & $.822$ & $.770$ & $10.3$\,s\\
2-step probe & $.923$ & $.903$ & $.835$ & $11.2$\,s\\
\midrule
\multicolumn{5}{l}{\emph{matched cost, 100 cells}}\\
forecast & $.80$ & -- & $.65$ & $1\times$\\
probe, 1 question per subject & $.31$ & -- & $.35$ & $2\times$\\
probe, 4 questions per subject & $.65$ & -- & $.55$ & $5\times$\\
probe, 8 questions per subject & $.88$ & -- & $.77$ & $10\times$\\
forecast-guided probe, top-8 subjects & -- & -- & $.77$ & $4.9\times$\\
\bottomrule
\end{tabular}
\end{table}

\section{The Structure Reduces Forgetting}\label{sec:protect}
If the tangent geometry identifies the directions that carry interference, selectively
constraining those directions should reduce it. We use the spectral output-space penalty
of \citet{hidekel2026lowrank} as an intervention:
\begin{equation}\label{eq:reg}
\mathcal{L}=\mathcal{L}_{\mathrm{new}}(\theta)+\frac{\mu}{k}\sum_{\tau}
\big\lVert U_k^{(\tau)\top}\big(z(\theta,X_\tau)-z_\tau^{\mathrm{ref}}\big)\big\rVert^2 ,
\end{equation}
where $U_k^{(\tau)}$ spans the top-$k$ eigenspace of $K_{AA}$ on stored task-$\tau$
anchors. Full continual-learning tables and protocol details are in App.~\ref{app:ablation};
standard replay and GPM are competitive or better in several settings, so we make
no state-of-the-art method claim.

At language-model scale
we hold the anchors, rank and penalty strength fixed and change only the protected
subspace. The top eigenspace removes $79.8\%$ of the cross-entropy damage, versus
$71.8\%$ for a random rank-matched subspace, $67.0\%$ for an axis-aligned selection of
large kernel-diagonal outputs, and $32.8\%$ for the bottom eigenspace; the complete
basis removes $75.2\%$ (Table~\ref{tab:lmctrl}). Thus anchoring itself explains much of
the protection, but the identity of the subspace contributes additional signal. \rev{With rank
\emph{and} penalty curvature matched across arms, the top eigenspace removes $63$--$72\%$ of the
damage against $25$--$41\%$ for random subspaces (Table~\ref{tab:stiff}). Where fine-tuning
destroys accuracy (Pythia-1.4B), removing the single forecast direction from each update
recovers $12$--$16$ accuracy points, and anchoring the top eigenspace recovers more than a random
subspace of equal curvature (Table~\ref{tab:accrecover}).} The same
penalty also reduces forgetting on frozen vision backbones and LoRA adapters\rev{, and composes
with LoRA continual-learning methods (App.~\ref{app:ablation})}.

\begin{table}[t]\centering\scriptsize
\caption{Matched rank \emph{and} penalty curvature. Each anchored mode is weighted by $\tau/\kappa_i$
with one common $\tau$ (random arms: full $k{\times}k$ whitening), so every arm adds curvature $\tau$ on
each protected direction and only the subspace differs.
Share of the unpenalised damage removed (mean $\Delta$CE). Setting of Table~\ref{tab:lmctrl},
$\mu{=}0.01$, 12 configuration--seed pairs. Bold: best in each column.}\label{tab:stiff}
\setlength{\tabcolsep}{6pt}
\begin{tabular}{lcc}
\toprule
anchored subspace & $k{=}8$ & $k{=}16$\\
\midrule
top-$k$ of $\KAA$ & $63.4\%$ ($+0.560$) & $\mathbf{72.0\%}$ ($+0.428$)\\
oracle: realised-drift subspace & $\mathbf{65.9\%}$ ($+0.521$) & $71.9\%$ ($+0.430$)\\
random rank-$k$ & $25.4\%$ ($+1.141$) & $40.8\%$ ($+0.906$)\\
bottom-$k$ of $\KAA$ & $24.7\%$ ($+1.151$) & $24.0\%$ ($+1.163$)\\
\bottomrule
\end{tabular}
\end{table}

\begin{table}[t]\centering\scriptsize
\caption{Recovering task-$A$ accuracy where fine-tuning destroys it. Pythia-1.4B, task $A$ = SST-2,
LoRA $r{=}16$, task $B$ trained for 200 SGD steps. Accuracy points recovered relative to the
unprotected run of the same seed (mean $\pm$ s.d.). Projection arms remove one direction from
every task-$B$ gradient. The two blocks are separate batches, each scored against its own
unprotected runs. Bold: best in each column within a batch (ties all bold).}\label{tab:accrecover}
\setlength{\tabcolsep}{5pt}
\begin{tabular}{lccc}
\toprule
arm & RTE & QNLI & QQP\\
\midrule
\multicolumn{4}{l}{\emph{batch 1, 5 seeds}}\\
accuracy lost, unprotected & $-15.5$ & $-12.0$ & $-20.8$\\
forecast direction & $+14.7{\pm}4.4$ & $\mathbf{+11.9}{\pm}2.5$ & $+16.2{\pm}1.5$\\
random direction & $+0.0$ & $+0.0$ & $+0.0$\\
task-$A$ gradient (OGD) & $+11.7{\pm}4.4$ & $+9.5{\pm}3.7$ & $+10.3{\pm}2.1$\\
Eq.~\eqref{eq:reg}, top-16 $\KAA$, $\mu{=}10$ & $\mathbf{+15.6}{\pm}7.8$ & $\mathbf{+11.9}{\pm}7.2$ & $\mathbf{+20.9}{\pm}4.3$\\
Eq.~\eqref{eq:reg}, random, equal curvature, $\mu{=}10$ & $+14.5{\pm}4.5$ & $\mathbf{+11.9}{\pm}4.1$ & $+18.1{\pm}2.6$\\
\midrule
\multicolumn{4}{l}{\emph{batch 2, 3 seeds}}\\
accuracy lost, unprotected & $-19.0$ & $-16.9$ & $-24.2$\\
Eq.~\eqref{eq:reg}, top-16 $\KAA$, $\mu{=}1$ & $\mathbf{+20.1}{\pm}1.0$ & $\mathbf{+16.9}{\pm}0.7$ & $\mathbf{+22.4}{\pm}1.3$\\
Eq.~\eqref{eq:reg}, random, equal curvature, $\mu{=}1$ & $+15.9{\pm}2.7$ & $+15.4{\pm}0.7$ & $+17.4{\pm}1.3$\\
\bottomrule
\end{tabular}
\end{table}

\section{Limitations}\label{sec:limits}
The predictor evaluates tangent geometry before adaptation, so its reliability
is limited to a regime-dependent horizon as the representation and kernel evolve
(\S\ref{sec:horizon}). It predicts drift directions and relative vulnerability,
rather than forgetting magnitudes. The exact transport identity does not itself
guarantee the accuracy of this local approximation. Our language-model results
primarily support raw transport, while the curvature contribution is isolated
only in the frozen-backbone setting. Feature-learning evidence remains limited
to a small set of configurations with a dominant shared drift component, and
the structural bounds are not informative at the measured operating points.

The language-model protection results also require a distinction between loss
and accuracy: \rev{on the four-step MMLU grid}, the penalty mainly reduces
cross-entropy degradation rather than recovering correct answers\rev{; where fine-tuning
destroys accuracy (Pythia-1.4B), protection recovers most of it (Table~\ref{tab:accrecover})}. \rev{When cost is not limited, direct probes rank the damage more accurately, and the explicit
operator costs more than a short adaptation; its scalar form is cheaper than probing from two
candidate fine-tunes on (App.~\ref{app:llm}).}

\section{Conclusion}
Our central contribution is a function-space account that connects the geometry
of fine-tuning interference to its prediction and mitigation. The incoming
task supplies a learning signal, and the cross-task tangent kernel determines
how that signal reaches existing outputs. Their interaction gives interference
a measurable structure and makes relative vulnerability accessible before
adaptation begins.

The predictive content lies in this interaction: geometric overlap alone does
not determine which capabilities change, because the direction and scale of
the incoming signal and the optimizer's metric also matter. Our findings show
that tangent geometry can support useful local forecasts and identify
directions whose protection reduces degradation. The resulting connection
between structure, prediction, and intervention provides a foundation for a
broader theory of fine-tuning outcomes, with the evolution of the kernel
defining the central challenge beyond the local regime.\section*{Reproducibility Statement}
Code and artifacts will be released publicly upon acceptance. The release contains the
forecasting library and the continual-learning harness, the experiment drivers, the
per-run artifacts, and the scripts used to produce the reported results. Environments
are pinned and seeds are set explicitly in every driver and recorded per run. Core protocols, data splits, and evaluation metrics are summarised in the
appendices; full configurations and per-run artifacts will be released with the code.

\section*{AI Use Statement}
In this work, generative AI tools were used to assist with code development, to refine and rephrase manuscript text, and to help validate mathematical derivations and proofs. All AI-assisted code and mathematical arguments were reviewed and checked by the authors, and all AI-assisted text was revised by the authors before inclusion in the manuscript. Generative AI was not used for research ideation, for selecting research directions, or for formulating the scientific hypotheses and contributions of this work. The authors take full responsibility for the final content of the paper.

\section*{Ethics Statement}
This work studies how fine-tuning damages capabilities a model already has, using
public benchmarks and public pretrained checkpoints, with no human subjects and no
new data collection. The forecast identifies which capabilities an adaptation will
disturb, which is a dual-use property: it supports protecting safety-relevant
behaviour, and the same ranking could in principle indicate which behaviours are
easiest to erode. We judge the defensive value to dominate, since the quantities
involved are computed from a model and a dataset the adapting party already holds.

\bibliographystyle{iclr2027_conference}
\bibliography{main}

\appendix

\section{Proofs and Minimal Structural Checks}\label{app:proofs}

\paragraph{Gauss--Newton push-through.}
For Proposition~\ref{cor:cegn},
\[
\delta\theta^\star=-(J_B^\top H_BJ_B+\lambda I)^{-1}J_B^\top g_B,
\qquad \Delta z_A=J_A\delta\theta^\star.
\]
Using
\[
(J_B^\top H_BJ_B+\lambda I)^{-1}J_B^\top
=J_B^\top(H_BK_{BB}+\lambda I)^{-1}
\]
and $K_{AB}=J_AJ_B^\top$ gives Eq.~\eqref{eq:cegn}. Setting $H_B=I$ recovers the curvature-free ridge operator. Since the nonzero eigenvalues of $H_BK_{BB}$ coincide with those of $H_B^{1/2}K_{BB}H_B^{1/2}$, $H_BK_{BB}+\lambda I$ is invertible for every $\lambda>0$.

\paragraph{Proof of Proposition~\ref{prop:cegn}.}
Let $J_B=U\Sigma V^\top$. Then
$K_{AB}=J_AV\Sigma U^\top$ and
$(K_{BB}+\lambda I)^{-1}=U(\Sigma^2+\lambda I)^{-1}U^\top$, which gives the lazy filter $\sigma/(\sigma^2+\lambda)$. As $H_B\to0$,
$(H_BK_{BB}+\lambda I)^{-1}\to\lambda^{-1}I$, giving the confident-limit filter $\sigma/\lambda$.

\rev{\paragraph{Operator spectra.} Both operators are $T=J_AV\,D\,U^\top$ with $D$ the filter. If
$J_AV$ has full column rank, $\sigma_{\min}(J_AV)\sigma_i(D)\le\sigma_i(T)\le\sigma_{\max}(J_AV)\sigma_i(D)$,
so $\operatorname{srank}(D)/\kappa(J_AV)^2\le\operatorname{srank}(T)\le\kappa(J_AV)^2\operatorname{srank}(D)$.
The proposition orders the filters exactly and the operators only up to $\kappa(J_AV)^2$; the
$1.4$--$1.7\times$ ordering in Table~\ref{tab:frozen} is measured.}

\begin{figure}[h]\centering
\includegraphics[width=0.48\textwidth]{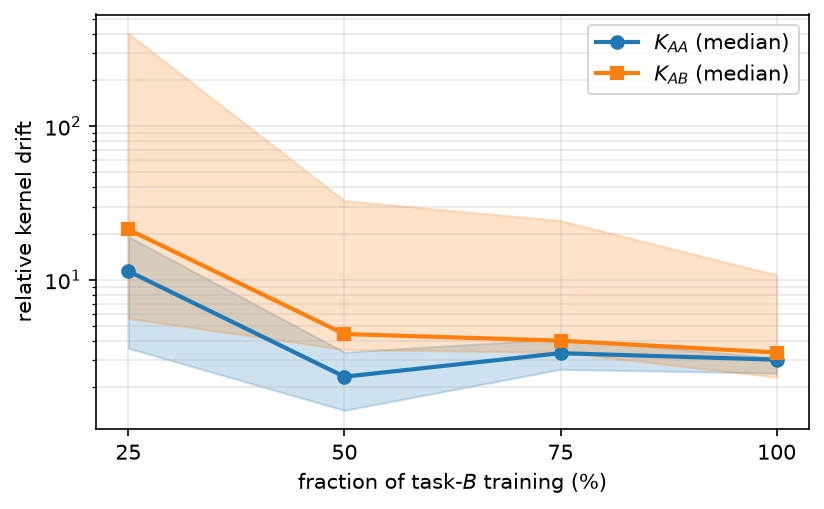}\hfill
\includegraphics[width=0.48\textwidth]{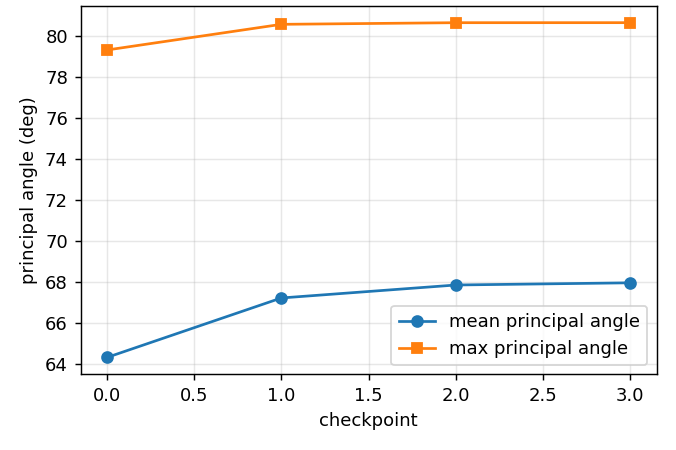}
\caption{Kernel movement under partial fine-tuning on Split-CIFAR-10. Left: relative Frobenius kernel drift. Right: angle between the top-$k$ eigenspace at $\theta_A$ and later checkpoints.}\label{fig:drift}
\end{figure}

\paragraph{Proof of Lemma~\ref{thm:rotate}.}
For $w(t)=K_{AB}(t)g_B(t)$,
\[
(I-P_k(0))w=(I-P_k(0))P_k(t)w+(I-P_k(0))(I-P_k(t))w.
\]
The first term is at most $\sin\Theta_k(t)\lVert w(t)\rVert$ and the second at most $\varepsilon_t$. Integrating and using
$\Delta z_A(T)=-\int_0^T w(t)\,dt$ proves the lemma. The Davis--Kahan variant of \citet{yu2015davis} gives
\[
\sin\Theta_k(t)\le
\frac{2\min\{\sqrt{k}\lVert\Delta K_{AA}(t)\rVert_{\rm op},\lVert\Delta K_{AA}(t)\rVert_F\}}{\gamma_k(0)}.
\]
At the measured partial-fine-tuning operating point, the instantaneous tail is small ($0.08$--$0.11$ of $\lVert w\rVert$) while the top-$k$ subspace rotates strongly, so rotation is the dominant observed source of leakage.

\paragraph{Concentration controls.}
On the Split-CIFAR-10 experiment of Figure~\ref{fig:energy}, the leading ten directions contain $0.9909$ of realised drift energy versus $0.0486$ for a matched-dimension Haar-random subspace. This concentration is not universal: on the five frozen Split-CIFAR-100 backbones, ten of 2000 directions contain only $0.0255\pm0.0161$, and reaching 90\% requires $963\pm186$ directions. We therefore use the eigenspace ordering, not universal low rank, as the general claim.

\section{Regulariser Experiments}\label{app:ablation}

\begin{table}[t]\centering\scriptsize
\caption{Continual-learning comparison on Split-CIFAR-100 (5 seeds). Accuracy is higher-is-better and forgetting lower-is-better. Output-space methods use the same 200 anchors per task; the bottom rows compose the spectral penalty with replay.}
\label{tab:methods}
\setlength{\tabcolsep}{4pt}
\begin{tabular}{llcccc}
\toprule
 & & \multicolumn{2}{c}{ResNet-50} & \multicolumn{2}{c}{CLIP ViT-B/32} \\
method & track (memory) & acc$\uparrow$ & fgt$\downarrow$ & acc$\uparrow$ & fgt$\downarrow$ \\
\midrule
ER     & replay ($M{=}2000$) & $.620{\pm}.011$ & $.210{\pm}.015$ & $\mathbf{.693}{\pm}.009$ & $.187{\pm}.015$ \\
DER++  & replay ($M{=}2000$) & $.583{\pm}.011$ & $.107{\pm}.004$ & $.678{\pm}.007$ & $.176{\pm}.007$ \\
\midrule
\textbf{spectral} & output-space, top-$k$ & $.632{\pm}.007$ & $.135{\pm}.007$ & $.624{\pm}.008$ & $.271{\pm}.014$ \\
full output & output-space, all modes & $.627{\pm}.005$ & $.239{\pm}.011$ & $.627{\pm}.009$ & $.291{\pm}.017$ \\
FROMP  & output-space, precision wt. & $.305{\pm}.024$ & $.654{\pm}.019$ & $.367{\pm}.013$ & $.603{\pm}.018$ \\
LwF    & output distillation & $.254{\pm}.015$ & $.328{\pm}.015$ & $.262{\pm}.023$ & $.568{\pm}.018$ \\
EWC    & parameter-space     & $.285{\pm}.021$ & $.676{\pm}.019$ & $.407{\pm}.017$ & $.553{\pm}.014$ \\
GPM    & gradient subspace   & $\mathbf{.641}{\pm}.009$ & $.185{\pm}.011$ & $\mathbf{.652}{\pm}.009$ & $.195{\pm}.018$ \\
no-reg & none                & $.266{\pm}.016$ & $.701{\pm}.011$ & $.293{\pm}.024$ & $.692{\pm}.023$ \\
\midrule
ER\,+\,spectral   & composition & $\mathbf{.635}{\pm}.005$ & $.111{\pm}.010$ & $.683{\pm}.011$ & $.163{\pm}.005$ \\
DER++\,+\,spectral& composition & $.565{\pm}.009$ & $\mathbf{.069}{\pm}.008$ & $.660{\pm}.011$ & $.179{\pm}.013$ \\
\bottomrule
\end{tabular}
\end{table}

\begin{table}[t]\centering\scriptsize
\caption{LoRA continual-learning comparison on Split-CIFAR-100 (5 seeds). The all-modes anchor uses the complete anchor-estimable output space; top-$12$ restricts it to the leading modes. $\dagger$ marks settings that fail to learn in at least one column.}\label{tab:adapter}
\begin{tabular}{llccccc}
\toprule
 & & \multicolumn{2}{c}{LoRA ViT acc $\uparrow$} & fgt $\downarrow$ & CLIP-LoRA \\
method & track (memory) & shared lr & own lr & own lr & acc $\uparrow$ \\
\midrule
DER++ & replay ($M{=}1000$) & 0.736$\pm$.013 & 0.736 & $0.177{\pm}.019$ & 0.420$\pm$.033 \\
DER++\,+\,output anch. & composition & \textbf{0.745} & n/a & $\mathbf{0.124}{\pm}.010$ & n/a \\
\midrule
\textbf{output anchor} & output-space, all modes & \textbf{0.682}$\pm$.022 & \textbf{0.707}$\pm$.010 & $\mathbf{0.092}{\pm}.014$ & \textbf{0.322}$\pm$.035 \\
output anchor, top-$12$ & output-space, top-$k$ & n/a & 0.706$\pm$.009 & $0.124{\pm}.017$ & n/a \\
EWC$^\dagger$ & parameter-space & 0.148$\pm$.151 & 0.626$\pm$.007 & $0.081{\pm}.014$ & 0.013$\pm$.004 \\
no-reg$^\dagger$ & none & 0.083$\pm$.062 & 0.524$\pm$.019 & $0.345{\pm}.024$ & 0.043$\pm$.029 \\
\bottomrule
\end{tabular}
\end{table}

\paragraph{Protocol.}
All continual-learning results are class-incremental with a shared head and no task ID at test. We report final average accuracy and standard average forgetting. Split-CIFAR-100 uses ten tasks; frozen-backbone experiments train only the linear head, while the LoRA experiments adapt rank-8 modules. Baselines are tuned over fixed grids; full configurations will be released with
the experimental artifacts. The penalty is evaluated as a structural intervention, not as a state-of-the-art continual-learning method.

\begin{table}[t]\centering\scriptsize
\caption{Language-model anchoring on Qwen2.5-1.5B-Instruct. Entries are mean held-out MMLU CE increase at 64 steps; lower is better. Both penalised arms use the same 56 anchors and $\mu=0.1$ (3 seeds).}\label{tab:lmreg}
\setlength{\tabcolsep}{6pt}
\begin{tabular}{llccc}
\toprule
task $B$ & optimizer & no penalty & top-$k$ & full output \\
\midrule
mathematics & SGD   & $+1.144{\pm}.059$ & $+0.145{\pm}.018$ & $+0.164{\pm}.027$ \\
computer sci.\ & SGD   & $+1.269{\pm}.084$ & $+0.312{\pm}.174$ & $+0.212{\pm}.020$ \\
mathematics & AdamW & $+1.840{\pm}.384$ & $+0.176{\pm}.024$ & $+0.160{\pm}.039$ \\
computer sci.\ & AdamW & $+1.866{\pm}.232$ & $+0.214{\pm}.024$ & $+0.182{\pm}.033$ \\
\bottomrule
\end{tabular}
\end{table}

\paragraph{Language-model anchor protocol.}
We apply Eq.~\eqref{eq:reg} during rank-4 LoRA fine-tuning of Qwen2.5-1.5B-Instruct on mathematics or computer-science MMLU targets, using 56 anchor questions disjoint from evaluation. We sweep $\mu\in\{0.01,0.1,1\}$ and require task-$B$ train CE $\le0.10$ and task-$A$ accuracy within $0.03$ of the unpenalised run. At the best qualifying setting, pooled $\Delta$CE drops from $+1.530$ to $+0.212$ (86\%); recomputing over all evaluation subjects gives 85.5\%. The effect is primarily calibration: task-$A$ accuracy changes by less than one point, and full-output anchoring performs similarly after tuning.

\begin{table}[h]\centering\scriptsize
\caption{Matched-rank subspace control at language-model scale. Anchors, rank $k=112$, and $\mu=0.01$ are fixed; only the protected projector changes. Entries pool 12 configuration--seed pairs.}\label{tab:lmctrl}
\setlength{\tabcolsep}{7pt}
\begin{tabular}{lcc}
\toprule
anchored subspace & $\Delta$CE at $64$ steps & damage removed \\
\midrule
none                    & $+1.530{\pm}.400$ & n/a \\
top-$k$ of $\KAA$       & $\mathbf{+0.309}{\pm}.090$ & $79.8\%$ \\
full output             & $+0.380{\pm}.120$ & $75.2\%$ \\
random rank-$k$         & $+0.432{\pm}.114$ & $71.8\%$ \\
largest $\mathrm{diag}\,\KAA$ & $+0.505{\pm}.120$ & $67.0\%$ \\
bottom-$k$ of $\KAA$    & $+1.028{\pm}.150$ & $32.8\%$ \\
\bottomrule
\end{tabular}
\end{table}

\paragraph{Matched-rank control.}
Fixing anchors, rank and penalty strength while changing only the projector yields the ordering in Table~\ref{tab:lmctrl} in all 12 paired cells. The top eigenspace outperforms random, diagonal, and bottom-eigenspace controls, but the complete-basis arm still removes 75.2\% of the damage. Thus the subspace matters, while anchoring itself remains the dominant intervention.

\rev{\paragraph{Matched curvature.} In Table~\ref{tab:lmctrl} an eigen-aligned and a random arm add
different curvature, since the penalty weights modes by their $\KAA$ eigenvalue. With curvature
equalised (Table~\ref{tab:stiff}) the top eigenspace removes $2.5\times$ ($k{=}8$) and $1.8\times$
($k{=}16$) the damage of a random subspace ($12/12$ pairs, $p{=}0.0005$), nearly as much as an oracle
built from the realised drift. A variant that whitens each arm by its own stiffness leaves the
arms at unequal curvature and favours the random arm ($70.6\%$ against $62.9\%$); the common-$\tau$
design removes that confound.}

\rev{\paragraph{Accuracy recovery.} Task-$B$ training CE moves by at most $0.01$ under the projection
arms. At $\mu{=}10$ any 16-dimensional anchor recovers most of the loss; at $\mu{=}1$ the top
eigenspace leads the random one in $9/9$ paired seeds. Anchoring all 128 outputs recovers as much
but costs more of task $B$ (QQP accuracy $0.47$ against $0.55$ for the top eigenspace).}

\rev{\paragraph{Composition with LoRA continual-learning methods.} These methods constrain the
adapter in parameter space and the anchor constrains outputs, so we test combinations.
O-LoRA \citep{wang2023olora} in our harness: accuracy $0.515\to0.572$, forgetting $0.358\to0.170$.
InfLoRA \citep{liang2024inflora}, authors' code and protocol (Split-CIFAR-100, 3 seeds): top-1
$86.6\to87.57{\pm}0.61$. EWC on LoRA following \citet{zheng2026ewclora}
(Table~\ref{tab:adapter} harness, 5 seeds): $0.626/0.080$ alone, anchor alone $0.707/0.091$,
combined $0.714/0.058$. KeepLoRA \citep{luo2026keeplora}, authors' code and protocol (MTIL,
3 seeds): our run matches the published Transfer/Avg/Last within $0.1$; adding the anchor
($\mu{=}0.1$) cuts forgetting from $1.49$ to $0.33$ with Transfer unchanged, at a cost in
later-task plasticity (Last $86.07\to83.40$); a weaker anchor ($\mu{=}0.01$, one seed)
gives forgetting $0.41$ with Last unchanged ($86.1$). Unlike KeepLoRA and EWC-LoRA, the anchor
stores inputs (64 per task here) and, in this protocol, doubles the training step
($0.39$ against $0.19$\,s); it adds nothing at inference. GPM \citep{saha2021gpm} on CLIP, frozen protocol:
$0.627/0.252\to0.636/0.204$. ER under LoRA: forgetting $0.165\to0.128$ at equal accuracy.}

\section{Ridge and Curvature Controls}\label{app:lambda}

\paragraph{Oracle scalar control.}
On the five frozen backbones, the curvature-aware predictor exceeds a per-transition oracle scalar $H_B=\alpha I$ by $+0.0116$ to $+0.0155$ in drift cosine. This is only 13--18\% of its larger margin over the uncalibrated curvature-free reference; the remainder is attributable to ridge scale. The operator stable ranks in Table~\ref{tab:frozen} give $\mathrm{sr}(T_{\rm lazy})/\mathrm{sr}(T_{\rm GN})\approx1.4$--$1.7$ across the five backbones.

\paragraph{Fixed-ridge evaluation.}
All main-text frozen-regime numbers use $\lambda=1$ fixed a priori. Re-running the controlled networks with this fixed value reproduces the swept results to within the reported precision, and choosing another fixed $\lambda$ changes the Section~\ref{sec:exp_frozen} cosine by at most $0.005$.

\section{Language-Model Experiments}\label{app:llm}

\paragraph{Setup.}
The base configuration is Qwen2.5-1.5B-Instruct with rank-4 LoRA on query/value projections. The vector forecast is scalarised as $g_A^\top\Delta z_A^{\rm GN}$ per probe and averaged within MMLU subject. We use $\lambda=c\,\mathrm{tr}(K_{BB})/m_B$: Qwen development cells choose $c$ on a disjoint fit split, while the held-out model families use the frozen value $c=1$. Evaluation always uses disjoint subjects. \rev{Task $A$ is 28 MMLU subjects $\times$ 8 test
questions (8 fit subjects calibrate $c$; the other 20 carry every number); task $B$ is 24 questions
from three mathematics or three computer-science subjects, full batch. LoRA $r{=}4$, $\alpha{=}16$;
SGD $\eta{=}5{\cdot}10^{-3}$, AdamW $\eta{=}10^{-4}$; five seeds; 20{,}000-draw permutation tests
with Benjamini--Hochberg correction; model and Jacobians in fp32, kernels and solves in fp64.
Fit subjects: anatomy, marketing, prehistory, sociology, high-school biology, professional
medicine, international law, human aging. Evaluation subjects: astronomy, world religions, moral
scenarios, high-school geography, professional psychology, nutrition, management, college
biology, clinical knowledge, college medicine, philosophy, jurisprudence, professional law,
high-school psychology, miscellaneous, public relations, security studies, US foreign policy,
virology, global facts. Task $B$: high-school mathematics, elementary mathematics and abstract
algebra (math), or college CS, computer security and high-school CS (CS).}

\begin{table}[h]\centering\scriptsize
\caption{Four-step capability-ranking results. Entries are Spearman correlations with realised per-subject CE change on 20 held-out MMLU subjects (5 seeds per configuration). The lower block contains model families not used to develop the predictor. \rev{Grad-sim is the cosine in its conventional sign; the sign-aligned comparison is in Table~\ref{tab:probe}.}}\label{tab:llm_grid}
\setlength{\tabcolsep}{3.2pt}
\begin{tabular}{llccccccc}
\toprule
adapt. & opt.\ & forecast & raw transp. & Adam-metric & blind marg. & base CE & grad-sim & $\Delta$CE \\
\midrule
0.5B$\to$math & SGD   & $+0.56{\pm}.23$ & $+0.54{\pm}.27$ & $+0.54{\pm}.25$ & $+0.02{\pm}.28$ & $-0.06{\pm}.28$ & $-0.52{\pm}.33$ & $\mathbf{+.026}$ \\
0.5B$\to$math & AdamW & $+0.86{\pm}.05$ & $+0.85{\pm}.06$ & $+0.93{\pm}.05$ & $-0.29{\pm}.22$ & $-0.38{\pm}.34$ & $-0.80{\pm}.10$ & $\mathbf{+.003}$ \\
1.5B$\to$math & SGD   & $+0.60{\pm}.38$ & $+0.60{\pm}.38$ & $+0.62{\pm}.35$ & $-0.32{\pm}.21$ & $-0.42{\pm}.30$ & $-0.43{\pm}.34$ & $-.049$ \\
1.5B$\to$math & AdamW & $+0.79{\pm}.12$ & $+0.79{\pm}.12$ & $+0.92{\pm}.09$ & $-0.58{\pm}.12$ & $-0.71{\pm}.14$ & $-0.55{\pm}.18$ & $-.064$ \\
3B$\to$math & SGD   & $+0.96{\pm}.02$ & $+0.96{\pm}.02$ & $+0.89{\pm}.10$ & $-0.32{\pm}.18$ & $-0.42{\pm}.17$ & $-0.75{\pm}.08$ & $-.002$ \\
3B$\to$math & AdamW & $+0.88{\pm}.11$ & $+0.88{\pm}.11$ & $+0.94{\pm}.03$ & $-0.31{\pm}.15$ & $-0.41{\pm}.16$ & $-0.71{\pm}.12$ & $-.005$ \\
1.5B$\to$CS & SGD   & $+0.69{\pm}.17$ & $+0.69{\pm}.17$ & $+0.63{\pm}.16$ & $-0.35{\pm}.22$ & $-0.37{\pm}.25$ & $-0.42{\pm}.18$ & $-.037$ \\
1.5B$\to$CS & AdamW & $+0.75{\pm}.15$ & $+0.75{\pm}.15$ & $+0.91{\pm}.03$ & $-0.53{\pm}.18$ & $-0.62{\pm}.22$ & $-0.60{\pm}.12$ & $-.056$ \\
\midrule
L-1B$\to$math & SGD & $+0.92{\pm}.05$ & $+0.92{\pm}.06$ & $+0.86{\pm}.10$ & $-0.27{\pm}.27$ & $-0.39{\pm}.25$ & $-0.82{\pm}.06$ & $-.020$ \\
L-1B$\to$math & AdamW & $+0.96{\pm}.03$ & $+0.97{\pm}.01$ & $+0.97{\pm}.02$ & $-0.42{\pm}.18$ & $-0.55{\pm}.19$ & $-0.86{\pm}.05$ & $-.036$ \\
L-3B$\to$math & SGD & $+0.96{\pm}.03$ & $+0.96{\pm}.02$ & $+0.83{\pm}.09$ & $-0.25{\pm}.26$ & $-0.23{\pm}.23$ & $-0.75{\pm}.05$ & $-.005$ \\
L-3B$\to$math & AdamW & $+0.77{\pm}.07$ & $+0.77{\pm}.07$ & $+0.90{\pm}.05$ & $-0.20{\pm}.16$ & $-0.21{\pm}.17$ & $-0.65{\pm}.08$ & $-.006$ \\
L-3B$\to$CS & SGD & $+0.96{\pm}.03$ & $+0.96{\pm}.02$ & $+0.83{\pm}.07$ & $+0.14{\pm}.07$ & $+0.32{\pm}.10$ & $-0.61{\pm}.17$ & $-.006$ \\
L-3B$\to$CS & AdamW & $+0.87{\pm}.07$ & $+0.87{\pm}.06$ & $+0.96{\pm}.01$ & $+0.14{\pm}.16$ & $+0.31{\pm}.15$ & $-0.57{\pm}.16$ & $\mathbf{+.008}$ \\
M-7B$\to$math & SGD & $+0.14{\pm}.17$ & $+0.17{\pm}.22$ & $+0.21{\pm}.25$ & $+0.11{\pm}.54$ & $+0.06{\pm}.54$ & $-0.08{\pm}.27$ & $\mathbf{+.175}$ \\
M-7B$\to$math & AdamW & $+0.63{\pm}.17$ & $+0.59{\pm}.18$ & $+0.63{\pm}.20$ & $+0.00{\pm}.08$ & $-0.06{\pm}.22$ & $-0.35{\pm}.12$ & $\mathbf{+.066}$ \\
Phi$\to$math & SGD & $+0.83{\pm}.12$ & $+0.77{\pm}.19$ & $+0.85{\pm}.05$ & $-0.53{\pm}.14$ & $-0.68{\pm}.08$ & $-0.52{\pm}.16$ & $-.116$ \\
Phi$\to$math & AdamW & $+0.85{\pm}.10$ & $+0.80{\pm}.16$ & $+0.96{\pm}.02$ & $-0.63{\pm}.15$ & $-0.83{\pm}.10$ & $-0.54{\pm}.23$ & $-.156$ \\
\bottomrule
\end{tabular}
\end{table}

\paragraph{Main grid.}
Qwen2.5-0.5B/1.5B/3B are evaluated on mathematics and computer-science targets with SGD and AdamW. Twenty MMLU subjects are held out for evaluation and five seeds are used per configuration. The same protocol is then transferred without retuning to Llama-3.2-1B/3B, Mistral-7B-Instruct, and Phi-3.5-mini.

\begin{table}[h]\centering\scriptsize
\caption{Precision@$k$ for identifying the realised most-damaged capabilities among 20 held-out subjects. Ninety cells; chance is $k/20$.}\label{tab:patk}
\setlength{\tabcolsep}{6pt}\renewcommand{\arraystretch}{0.95}
\begin{tabular}{lcc}
\toprule
ranker & precision@$3$ & precision@$5$ \\
\midrule
\textbf{forecast (ours)} & $\mathbf{.619}{\pm}.281$ & $\mathbf{.711}{\pm}.214$ \\
\midrule
base CE & $.104{\pm}.171$ & $.162{\pm}.192$ \\
entropy & $.104{\pm}.178$ & $.218{\pm}.181$ \\
gradient norm & $.148{\pm}.207$ & $.207{\pm}.207$ \\
gradient similarity & $.030{\pm}.095$ & $.058{\pm}.109$ \\
gradient similarity, sign-flipped & $.437{\pm}.267$ & $.536{\pm}.194$ \\
\bottomrule
\end{tabular}
\end{table}

\paragraph{Most-damaged capabilities.}
Across the 90 four-step cells, the forecast reaches precision@5 $0.711\pm0.214$. The sign-flipped gradient-similarity oracle reaches $0.536\pm0.194$; canonical heuristics are below chance or near it in their natural orientation.

\rev{\paragraph{Probes, cost and complexity.} One SGD step realises $\dz=-\eta\KAB\gB+O(\eta^2)$, so
the one-step probe evaluates the transport identity exactly; the forecast ranks that one-step
damage at $0.91$. Over the 18 configurations the forecast leads the sign-aligned cosine in $18/18$
(mean $+0.195$, 95\% interval $[0.15,0.24]$, $p{=}7.6{\times}10^{-6}$) and trails the one- and
two-step probes by $0.05$ and $0.13$. The explicit-Jacobian forecast takes $65$\,s and
$11.3$\,GiB. The scalar score, equal to it to $\Delta\rho{=}0.004$ at this scale, needs the
per-capability gradients once ($17.9$\,s) and then $0.93$\,s per candidate, against $10.3$\,s for
a one-step probe with its evaluation ($0.93$\,s for the optimizer step, $9.3$\,s to evaluate the
224 probes), so per candidate it costs about one fine-tuning step and is cheaper than probing from
two candidates on. The forecast row of Table~\ref{tab:probe} is computed in the probe harness and
exceeds the Qwen mean of Table~\ref{tab:mainforecast} ($.760$) by $.010$. In general the
explicit forecast takes $m_A{+}m_B$ vector--Jacobian products, $O((m_A{+}m_B)\,p)$ memory and one
$m_B\times m_B$ solve; the scalar score takes one gradient per capability, cached, and one per
candidate.}

\begin{table}[t]\centering\scriptsize
\caption{Non-gradient baselines on the same four-step capability-ranking task. Each baseline is shown in the orientation that performs better; wins counts cells whose correlation exceeds the forecast.}\label{tab:cheap}
\setlength{\tabcolsep}{4pt}
\begin{tabular}{lcccccc}
\toprule
& \multicolumn{3}{c}{Qwen ($40$ cells)} & \multicolumn{3}{c}{held-out families ($50$ cells)} \\
ranker & $\rho$ & wins & $p$ & $\rho$ & wins & $p$ \\
\midrule
forecast & $+.760{\pm}.229$ & n/a & n/a & $+.789{\pm}.256$ & n/a & n/a \\
\midrule
NTK overlap, Frobenius & $+.076{\pm}.238$ & $1$ & $1.3$e$-11$ & $+.062{\pm}.208$ & $2$ & $8.9$e$-15$ \\
NTK overlap, operator & $+.120{\pm}.167$ & $1$ & $5.5$e$-12$ & $+.132{\pm}.199$ & $2$ & $1.2$e$-14$ \\
NTK projection of $\gB$ & $+.077{\pm}.247$ & $1$ & $1.8$e$-11$ & $+.059{\pm}.221$ & $2$ & $9.8$e$-14$ \\
CKA, eNTK features & $+.078{\pm}.160$ & $1$ & $3.6$e$-12$ & $+.076{\pm}.205$ & $3$ & $4.4$e$-14$ \\
CKA, hidden states & $-.000{\pm}.231$ & $1$ & $2.5$e$-11$ & $+.073{\pm}.189$ & $0$ & $1.8$e$-15$ \\
\bottomrule
\end{tabular}
\end{table}

\paragraph{Overlap baselines and gradient-norm control.}
NTK-overlap and CKA baselines remain far below the forecast on both Qwen and held-out families (Table~\ref{tab:cheap}). Partialling out the per-capability gradient norm changes the transport ranking from $+0.768$ to $+0.757$; hard norm matching leaves $+0.746$ with two strata and $+0.701$ with four. Thus the result is not explained by gradient norm alone.

\begin{table}[h]\centering\scriptsize
\caption{Adam-metric forecast versus the ordinary forecast by horizon. Entries give cells where the preconditioned score leads, mean $\Delta\rho$, and a paired two-sided $t$ test.}\label{tab:pmetric}
\setlength{\tabcolsep}{4pt}
\begin{tabular}{llccccccc}
\toprule
& & \multicolumn{3}{c}{AdamW} & \multicolumn{3}{c}{SGD} \\
grid & steps & leads & mean $\Delta\rho$ & $p$ & leads & mean $\Delta\rho$ & $p$ \\
\midrule
held-out ($n{=}25$) & 1  & $23/25$ & $+0.106$ & $4.0$e$-6$ & $1/25$ & $-0.098$ & $2.7$e$-7$ \\
held-out ($n{=}25$) & 4  & $19/25$ & $+0.069$ & $1.4$e$-3$ & $4/25$ & $-0.047$ & $7.4$e$-2$ \\
Qwen ($n{=}20$)     & 4  & $18/20$ & $+0.103$ & $4.9$e$-4$ & $7/20$ & $-0.030$ & $2.2$e$-1$ \\
Qwen ($n{=}20$)     & 16 & $10/20$ & $+0.009$ & $7.5$e$-1$ & $6/20$ & $-0.096$ & $3.7$e$-3$ \\
\bottomrule
\end{tabular}
\end{table}

\paragraph{Optimizer metric.}
The Adam-metric score improves the ordinary forecast under AdamW at the earliest horizons and degrades it under SGD, as predicted by the metric-specific transport. The AdamW advantage disappears by 16 steps, consistent with expiry of the local approximation.
\textbf{Preconditioner controls.}
Permuting the Adam second-moment diagonal across parameters preserves its marginal
distribution but eliminates the gain over the Euclidean forecast (0/10 wins).
Dispersion-matched random diagonals and Adam-shaped diagonals estimated on unrelated
inputs likewise fail to reproduce the optimizer-specific improvement.

\paragraph{Locality and held-out families.}
At four steps, forecast quality decreases as realised movement grows: across the 18 configurations, $\rho$ correlates at $-0.589$ with $|\Delta\mathrm{CE}|$. Predicted movement magnitude computed at $\theta_A$ ranks realised $|\Delta\mathrm{CE}|$ at $+0.925$. Across the 50 held-out-family cells, the pooled four-step forecast correlation is $+0.79\pm0.26$; Mistral-7B under SGD is the weakest configuration and also the most strongly moved.

\paragraph{Raw transport and prediction horizon.}
On the 40 Qwen cells, the calibrated Gauss--Newton score and raw transport are effectively identical ($+0.76\pm.23$ versus $+0.76\pm.24$), so the language-model result primarily supports transport rather than curvature. Across the dense step grid, pooled forecast correlation falls from $+0.907$ at one step to $+0.184$ at 16 steps and becomes negative thereafter, while prior competence rises in the opposite direction; they cross between 8 and 16 steps.

\begin{table}[h]\centering\scriptsize
\caption{Eq.~\eqref{eq:errdecomp} along the real SGD run (Qwen2.5-1.5B, math and CS $\times$ 5
seeds), in its discrete-step form: each predictor sums the transported forcing over the steps taken; entries are rank
correlations with the realised per-subject $\Delta$CE.}\label{tab:decomp}
\setlength{\tabcolsep}{5pt}
\begin{tabular}{lcccc}
\toprule
predictor & 4 steps & 8 & 16 & 32\\
\midrule
one-shot forecast, $\KAB(0)\gB(0)$ & $+0.64$ & $+0.42$ & $-0.00$ & $-0.23$\\
frozen geometry, true forcing, $\KAB(0)\gB(t)$ & $+0.64$ & $+0.42$ & $+0.00$ & $-0.23$\\
true geometry, frozen forcing, $\KAB(t)\gB(0)$ & $+0.89$ & $+0.81$ & $+0.78$ & $+0.84$\\
full path, $\KAB(t)\gB(t)$ & $+0.86$ & $+0.90$ & $+0.91$ & $+0.88$\\
\bottomrule
\end{tabular}
\end{table}

\rev{Updating the kernel beats updating the forcing in $37$ of $40$ (cell, horizon) pairs
($p\le0.014$ at each horizon); all inner products are exact VJPs at the visited parameters.}

\paragraph{Large-damage and boundary checks.}
On Pythia-1.4B with SST-2 probes and 200-step LoRA fine-tuning toward QQP, RTE or QNLI, final-step Spearman is $0.988$--$0.997$ and the predicted margin separates flipped from surviving examples at AUROC $0.98$ by 16 steps. Under deliberately aggressive Qwen fine-tuning, held-out subjects lose roughly 40 accuracy points and prior competence becomes the better ranker; this is the measured boundary regime discussed in Section~\ref{sec:horizon}.

\rev{\paragraph{Full-parameter fine-tuning.} Training all $494$M parameters of Qwen2.5-0.5B on the
same battery (math and CS $\times$ 5 seeds), the transport score ranks the four-step damage at
$0.98$ and $0.94$ under SGD at $\eta{=}10^{-5}$ and $3{\cdot}10^{-5}$, level with one- and two-step
probes, and at $0.92$ and $0.64$ after sixteen steps. At $\eta{=}10^{-4}$ one step already
overshoots and the score and the one-step probe both fall to $0.21$. Under AdamW, whose first
step is $-\eta\,\mathrm{sign}(g)$, the sign-transport score
$-\langle\nabla L_{A_i},\mathrm{sign}(\nabla L_B)\rangle$ reaches $0.64$ and $0.37$ at
$\eta{=}10^{-6}$ and $10^{-5}$, level with a one-step probe ($0.64$, $0.41$) and above base CE
($0.21$, $0.17$).}

\subsection{Preconditioned transport}\label{app:precond}
For $\dot\theta=-P(t)\nabla_\theta L_B$ with symmetric PSD $P$,
\[
\dot z_A=-J_APJ_B^\top g_B=-K^P_{AB}g_B,
\qquad K^P_{XY}:=J_XPJ_Y^\top .
\]
Writing $\Phi_X=J_XP^{1/2}$ reduces the ridge Gauss--Newton problem in the $P^{-1}$ metric to the Euclidean case, yielding
\[
\Delta z_A^{\rm GN,P}=-K^P_{AB}(H_BK^P_{BB}+\lambda I)^{-1}g_B.
\]
For Adam, the initial diagonal preconditioner is estimated from task-$B$ squared gradients. Freezing it at $\theta_A$ ignores later moment evolution, momentum, discreteness, and weight decay; Eq.~\eqref{eq:precond} is therefore an empirically tested local predictor rather than an exact model of AdamW.

\section{Partial Fine-Tuning}\label{app:capability_pred}
We unfreeze the last transformer block, \texttt{ln\_post}, and visual projection of CLIP ViT-B/32 and fine-tune on one Split-CIFAR-100 task. On 200 held-out CIFAR-10 probes, raw embedding-drift cosine is $0.948\pm0.012$, but 96.6\% of realised drift energy lies in one shared direction. After removing that component, cosine is $0.224\pm0.100$, still above a matched-norm random floor. The forecast ranks zero-shot damage at $0.714\pm0.118$ per point, but a constant-direction oracle is not statistically worse ($p=0.31$); hence the main text does not claim capability-ranking superiority in this regime.

A depth ladder over one, two, and four unfrozen ViT-B/32 blocks plus a ViT-B/16 control preserves a positive demeaned-cosine margin over random in all 20 cells, while the constant-direction oracle remains competitive on ranking. This experiment is therefore used only as evidence that directional tangent information survives moderate feature learning.

\end{document}